\documentclass[a4paper,fleqn]{cas-dc}

\usepackage[numbers]{natbib}
\usepackage{multirow} %added by Gervais following error
\usepackage[framemethod=tikz]{mdframed}
\usepackage{graphicx}
\usepackage{fontawesome5}
\usepackage{rotating} 
\usepackage{caption}
\usepackage{array}
\newcolumntype{M}[1]{>{\raggedright}m{#1}}
\usepackage{booktabs}
\usepackage{makecell}
\usepackage{longtable}
\usepackage{lscape}
\usepackage{tikz}
\usepackage{longtable}
\usepackage{hyperref}
\usepackage{pdflscape} 
\usepackage{lscape}
\usepackage{rotating}
\usepackage{makecell}
\usepackage{bbding}
\usepackage{multirow}
\usepackage{geometry}
\usepackage{afterpage}
\usepackage[utf8]{inputenc}
\usepackage{supertabular,booktabs}
\usepackage{algpseudocode}
\usepackage{algorithm}
\usepackage{mathtools, nccmath}
\usepackage{tabularx}
\usepackage{booktabs}
\usepackage{xcolor}
\usepackage{comment}
\usepackage{adjustbox}
\usepackage{caption}
\usepackage{pifont}
\usepackage{subcaption}
\usepackage{xurl}
\usepackage{hyperref} % Optional: makes URLs clickable; load xurl BEFORE hyperref
\usepackage[dvipsnames]{xcolor}

\def\tsc#1{\csdef{#1}{\textsc{\lowercase{#1}}\xspace}}
\tsc{WGM}
\tsc{QE}
\begin{document}
\let\WriteBookmarks\relax
\def\floatpagepagefraction{1}
\def\textpagefraction{.001}

\shorttitle{ADFR-iSAE Framework for Advanced Persistent Threat (APT) Attack Detection}  

%\shortauthors{}  

\title [mode = title]{ADFR-iSAE Framework for Advanced Persistent Threat (APT) Attack Detection}  

\tnotemark[1] 



\author[1]{Gervais Hatungimana}%[<options>]
%\cormark[3]
%\ead{21131195@students.ltu.edu.au}




\author[2]{Abdun Naser Mahmood}%[]

% Footnote of the second author

% Email id of the second author
%\ead{}




\author[3]{Mohammad Jabed Morshed Chowdhury}%[]

% Footnote of the second author
%\fnmark[3]

% Email id of the second author
%\ead{}
\ead{m.chowdhury@latrobe.edu.au}



\cortext[3]{Corresponding author}

\affiliation[1-3]{organization={Department of Computer Science and Information Technology, La Trobe University},
            %addressline={}, 
            city={Melbourne},
%          citysep={}, % Uncomment if no comma needed between city and postcode
            postcode={3086}, 
            state={VIC},
            country={Australia}}

\begin{abstract}
Advanced Persistent Threat (APT) campaigns continue to challenge organisations' cybersecurity programs. While researchers continue to develop machine learning models to enhance existing defensive capabilities, recent studies have revealed several limitations, including dependence on high-fidelity experimental environments \cite{Cantone2024IEEEAccess}\cite{Elangovan2026Generalization}, limited cross-dataset generalizability \cite{Cantone2024IEEEAccess}\cite{Elangovan2026Generalization}. Overlapping attack behaviours \cite{Xie2022Overlapping}. These limitations can hinder the reliability of NIDS models when deployed in diverse or previously unseen environments, affecting their generalisation and robustness.
In this paper, we address these limitations by developing a new framework that relies exclusively on generalizable behavioural features, avoiding being bound to local environments and specific applications and traffic domain profiles to ensure a quality baseline. The framework integrates a novel \textbf{Adaptive Flow Reconstruction (ADFR)} technique that transforms network packets into bi-directional flows and an \textbf{Inverse Stacked Autoencoder (iSAE)} Deep Learning model. The framework was evaluated in different environments to assess its generalisation capability under cross-environment conditions, achieving macro-average results of 93.89\% recall, 99.96\% precision, 96.83\% F1-score, and 0.0007 FPR in cross-environments. These results demonstrate the robustness of the proposed framework in detecting most malicious traffic while maintaining high precision and a very low false-positive rate. Compared with CICFlowMeter-based models, the ADFR technique alone improves recall by 60.49\% and F1-score by 47.24\%, demonstrating its potential for network traffic analysis. In addition, demonstrate how tools used in APT stages generate overlapping signals that may affect model robustness with the default class label. So, we developed an APT dataset with additional attack domain-related attributes that categorise flows by similar signals rather than just class labels and APT-stage activities.

\end{abstract}


%\item 
%\item 
%\item 

%\nocite{*}

% Keywords

\maketitle

% Main text
\section{Introduction}
\label{sec:1}

Advanced Persistent Threat (APT) actors are among the most impactful and strategically dangerous adversarial groups operating today, due to their persistence, resources, and ability to cause long‑term damage. Their operations are characterised by sustained access, multi‑phase intrusion workflows, and the systematic exploitation of heterogeneous environments spanning web‑facing applications, cloud infrastructures, and industrial control systems. Recent incident analyses underscore the increasing sophistication and operational breadth of APT campaigns, which now routinely integrate vulnerability exploitation, identity compromise, and modular post‑exploitation frameworks to achieve strategic objectives.

In 2024, an APT group maintained undetected access for several months within a Western European government portal responsible for monitoring energy‑distribution processes, illustrating the strategic value of persistent compromise in critical infrastructure. Throughout 2023 and 2024, additional APT operations targeted global fintech platforms, e‑commerce ecosystems, and cloud service gateways, resulting in credential theft, data exfiltration, and cascading impacts across interconnected organisations.

APT activity has increasingly expanded into cloud‑centric environments, where identity misconfigurations, multi‑tenant architectures, and distributed service dependencies provide fertile ground for stealthy lateral movement. In 2025, the China‑linked group “Chaya\_004” exploited a critical SAP NetWeaver vulnerability (CVE‑2025‑31324) to deploy Brute Ratel C4 payloads and establish durable access within industrial and governmental networks \cite{thehackernews_sap_2025}. Similarly, the “ToolShell” campaign leveraged chained zero‑day vulnerabilities in Microsoft SharePoint (CVE‑2025‑49704 and CVE‑2025‑53770) to harvest credentials and pivot across enterprise environments \cite{sentinelone_toolshell_2025}. Telemetry from Cisco Talos reported that 35\% of cases analysed in Q4 2024 involved persistent access mechanisms, highlighting their centrality in contemporary intrusion operations \cite{cisco_talos_q4_2024}. FortiGuard Labs further documented a Middle Eastern campaign targeting IIS servers to compromise national infrastructure assets \cite{cyberpress_iis_2025}.

Collectively, these incidents reflect a broader evolution in APT tradecraft. Persistence is now maintained through a diverse set of techniques including web shells, cloud identity manipulation, scheduled tasks, living‑off‑the‑land binaries (LOLBins), and covert command‑and‑control channels that enable adversaries to operate for extended periods while evading conventional monitoring. This persistent access underpins espionage, supply chain compromise, and increasingly, extortion‑driven operations. 

Traditional defensive measures such as input validation, file‑integrity controls, restrictive permissions, Web Application Firewalls (WAFs), identity governance, and log monitoring exhibit some limitations when confronted with adaptive, multi‑vector APT activity. These constraints have motivated a shift toward layered, behaviour‑driven detection methodologies capable of correlating anomalous activity across endpoints, cloud services, identity systems, and application layers. 

Most defensive controls are designed to prevent the delivery or execution of malicious payloads at the endpoint. However, this assumption breaks down in the presence of zero‑day vulnerabilities, advanced evasion techniques, and insider threats. Under these conditions, adversaries can bypass endpoint protections entirely and maintain undetected presence within the environment. Consequently, it becomes essential to extend monitoring beyond endpoint‑centric telemetry toward comprehensive network‑level visibility, enabling detection of anomalous behaviour even when host‑based controls fail.

\textit{How can network‑layer behavioural signals be leveraged to detect adversarial activity that evades endpoint delivery and execution‑prevention defences?}. In this paper, we address these limitations by developing a framework that relies exclusively on network behavioural features, avoiding dependence on local environment and application-specific and is trained on none-overlapping samples.  To assess the robustness of the proposed approach, the model is evaluated across different environments for cross-environment assurance.

The comparison of our study with recently published related works is presented inTable~\ref{tab:comparison}. The comparison considers four key criteria including encrypted-traffic observability, cross-domain traffic robustness, behavioural-feature reliance, and cross-environment robustness. Here, encrypted-traffic observability indicates whether the proposed approach can operate using observable features from encrypted network traffic without relying on payload contents. Behavior overlap indicates whether the approach considered behavior overlap frequently exists in attack captures. Generalizable features  indicates whether detection relies exclusively on traffic behavioural characteristics rather than environment-specific statistical or identity features. Finally, cross-environment robustness indicates whether the approach is validated across distinct network or operational environments rather than within a single benchmark environment.

\subsection{Contributions}
The main contributions of this work are as follows:
\label{Contribution}
\begin{enumerate}

\item\textbf{Novel flow reconstruction technique:} 
Traditional flow reconstruction tools such as CICFlowMeter determine the flow direction based on the first observed packet rather than protocol handshakes. The source and destination socket pair of that packet defines the forward direction, while packets in the opposite orientation are classified as backward. Consequently, in partial or mid-session captures, the same host may appear as either the forward or backward endpoint across flows despite communicating with the same peers over the same protocols and ports. Consequently, flow-based features may overlap between communicating hosts and reflect observation-dependent traffic behaviour rather than the intrinsic communication behaviour of individual endpoints.

This paper proposes Adaptive Flow Reconstruction (ADFR), a novel technique for aggregating packets into bidirectional flows. Unlike traditional approaches, ADFR determines endpoint roles by analysing TCP handshake events and control flags. Flow directions are therefore assigned according to host roles rather than the first observed packet, ensuring a consistent forward and backward orientation across multiple connections in which endpoints maintain the same role. This enables flow features to better represent endpoint communication behaviour rather than capture-dependent traffic observations. The experimental results show significant improvements compared to the widely used CICFlowMeter in this work.

\item \textbf{Generalized and Cross-Environment Design:}
Recent studies have shown that ML-based NIDS can experience substantial performance degradation when models are applied to traffic from different environments, highlighting the sensitivity of intrusion detection models to distribution shifts \cite{Cantone2024IEEEAccess,Elangovan2026Generalization}. To address this limitation, we introduce generalised behavioural features designed to capture intrinsic communication behaviour rather than environment-specific traffic characteristics. Our TCP-based representation applies to both encrypted and unencrypted communications and is evaluated across different environments to assess cross-environment generalisation.

\item \textbf{Compact and Scalable Feature Representation:}
We develop a compact representation using a small number of protocol-level behavioural features while excluding traffic-volume features. Its performance is evaluated across varying traffic sample sizes to assess robustness and scalability across different data volumes. In addition, these features enable the development of behavioural rules for well-known behaviour.

\item \textbf{New Benchmark Dataset:}
We develop a new benchmark dataset derived from DAT2020, containing ADFR-generated flows with benign and malicious class labels, together with twelve novel attack-profile labels for malicious flows. The benign and malicious labels are inherited from the original dataset, while the attack-profile labels are derived by grouping attacks according to similarities in their behavioural signals rather than by APT stage or attack tool.

\end{enumerate}

The remaining parts of this paper are organised as follows: Section 2 discusses recent related works detecting APT attacks. Section 3 presents the proposed framework. Section 4 discusses experimental results. Section 5 is the conclusion, discussion and future work.
\begin{table*}[htbp]
\centering
\caption{Design Comparison}
\label{tab:comparison}
\resizebox{\textwidth}{!}{%
\begin{tabular}{l|l|cccc}
\hline
\textbf{Study} &
\textbf{Detection Target} &
\makecell{\textbf{Encrypted-Traffic}\\\textbf{Observability}} &
\makecell{\textbf{Treat}\\\textbf{Behavior Overlap}} &
\makecell{\textbf{Strict}\\\textbf{Generalizable Features}} &
\makecell{\textbf{Evaluate}\\\textbf{Cross-Environment}} \\
\hline
\cite{fu2025wedigar} &
Webshell/Backdoor &
\ding{55} &
\ding{55} &
\ding{55} &
\ding{55} \\

\cite{Wang2023HybridIDS} &
\makecell{Network Intrusion (BoT-IoT)\\Network Intrusion (IDS2018)
} &
\checkmark&
\ding{55} &
\ding{55}&
\ding{55}\\
\cite{AlMamun2024APT} &
APT Attacks &
\checkmark &
\ding{55} &
\ding{55} &
\ding{55}\\

\cite{AlMamun2024FEGP} &
APT Attacks &
\checkmark&
\ding{55} &
\ding{55} &
\ding{55}\\

\cite{Neuschmied2022APT} &
APT Attack &
-- &
\ding{55} &
\ding{55} &
\checkmark \\

\cite{Liao2024MultiStep} &
APT Attacks &
-- &
\ding{55} &
\ding{55} &
\ding{55} \\

\cite{Xie2025Traffic2Chain} &
APT Attacks &
\ding{55} &
-- &
\ding{55} &
\checkmark \\
\cite{Maindargi} &
APT Attacks &
\checkmark &
\ding{55} &
\ding{55} &
\ding{55} \\
\cite{shaukat2026graph} &
DDOS and Botnet &
\checkmark &
\ding{55} &
\ding{55} &
\ding{55} \\
\textbf{This study} &
\textbf{APT Attacks} &
\textbf{\checkmark} &
\textbf{\checkmark} &
\textbf{\checkmark} &
\textbf{\checkmark} \\

\hline
\end{tabular}%
}
\end{table*}

%\section{Background}
\section{Related Works}

APT campaigns involve multiple stages, making network traffic an important source of evidence for detecting and correlating attacker activities. Network-based detection can also provide complementary evidence when host-based logs are incomplete, altered, or unavailable following system compromise. Therefore, this section focuses on studies that detect malicious activities corresponding to one or more APT stages, including reconnaissance, initial access, execution, persistence, privilege escalation, credential access, discovery, lateral movement, command and control, and data exfiltration, using network-traffic data. Studies primarily based on host/system event logs, audit logs, endpoint telemetry, or provenance data are excluded. Similarly, studies focusing only on isolated attacks, such as DDoS or botnets, without considering their relation to APT stages are outside the scope of this work.

%\subsubsection*{Semi-supervised ML}
Abdullah et al.~\cite{AlMamun2024APT} proposed a Genetic Programming (GP) algorithm to improve the classification of instances from the DAPT 2020 dataset into APT campaign stages. The method uses balanced accuracy rather than conventional accuracy as the primary optimisation criterion to account for the substantial class imbalance in the dataset. Although several features have been excluded during feature selection, the retained features are dominated by statistical ones. 

The author cleaned up some duplicate rows and merged all samples together before splitting them into training and testing parts using 80\% for training and 20\% for testing. Because the train–test split was performed after combining all attack and benign samples, the distribution of attack classes across subsets is not controlled. As a result, some attack types may be under‑represented or entirely absent in certain splits, while others may be disproportionately concentrated. This uncontrolled class dispersion introduces sampling noise, biases model learning, and reduces the robustness of the evaluation. The model was trained and tested only on the same benchmark dataset and has not been tested on different dataset sizes to evaluate performance scalability. The reported results include a precision of 37.87\%, a recall of 98.22\%, an F1-score of 93.61\%, a false-positive rate (FPR) of 1.95\%, a true-negative rate (TNR) of 98.05\%, and balanced accuracy of 89.27\%. For multi-class classification, an accuracy of 85.13\% is reported.

%\subsubsection*{Supervised ML Model}

Despite high class imbalance within NDIDS/APT datasets, Al Mamun et al.~\cite{AlMamun2024FEGP} proposed a supervised model with a Genetic Programming-based feature construction. The authors consider attack stages as classes using GP (FEGP). The binary transformation is class-specific rather than attack-versus-benign. For each GP tree, the negative class aggregates benign traffic with all other APT stages. Consequently, the resulting binary representation does not explicitly preserve the distinction between normal and malicious traffic, but instead represents a one-versus-rest discrimination for each APT stage. Despite cleaning up some noise, there is still high class imbalance between stages/classes, which would significantly affect supervised machine learning. The final binary dataset was trained on multiple supervised machine learning models, achieving a balanced accuracy of 79.28\% and 83.14\% on dapt2020 and unravelled datasets, respectively. Although the paper presents results on two datasets, it is worth noting that both datasets were evaluated independently without cross-environment testing. 

Fu et al.\cite{fu2025wedigar} proposed WeDIGAR, a lightweight webshell detection framework designed for resource-constrained environments such as satellite and UAV networks. The framework aims to detect malicious webshell activity by analysing HTTP response bodies and extracting both structural and semantic information. To reduce irrelevant information, WeDIGAR uses a causal graph-based approach before applying a Random Forest classifier to distinguish webshell-related traffic from normal traffic. The authors evaluate the framework using a dataset collected through a Web Application Firewall (WAF), containing 9,114 webshell samples and 241,207 normal samples. The experimental results demonstrate high detection performance, with the framework achieving over 99.35\% F1-score. However, the approach is specifically designed for webshell detection rather than general APT detection, meaning that its applicability to broader post-execution APT activities is limited. The performance across different environments and sample sizes has not been tested. In addition, because the approach analyses HTTP response bodies, its effectiveness may be limited when the relevant traffic is encrypted using HTTPS, unless the traffic is decrypted before analysis.

Neuschmied et al \cite{Neuschmied2022APT} propose a multi-stage autoencoder approach combining an autoencoder with VAE-Prob for APT detection. The model is trained in a semi-supervised setting using benign traffic from Monday in CICIDS2017 and uses 54 CICFlowMeter features. For evaluation, Contagio APT traffic is combined with CICIDS2017 traffic, treating benign and conventional attack traffic as background and assuming that APT attacks exhibit distinguishable traffic characteristics. The datasets are integrated by modifying the victim IP addresses in Contagio to correspond to the CICIDS2017 victim network. This introduces a potential dependency on the selected features; if IP- or connection-identity-related features were retained among the 54 features, the address transformation could alter the resulting feature distribution. Since the paper does not explicitly identify the retained 54 features, if IP- or connection-identity-related features were retained, it would introduce dependency on connection-identity features. The overall results are 0.80\%,49.00\%,91.90\% precision, recall and F1, respectively, for testdataset1 and  41.90\%, 91.30\%, 45.20\% for the unseen dataset. Although the method utilises samples from different datasets, it is worth noting that the model was not tested in a different environment from where it was trained.

Liao et al\cite{Liao2024MultiStep}. proposed an APT detection method based on multi-step attack stages and multi-information fusion that represents network traffic as a graph capturing relationships among flows and temporal dependencies between attack steps. The identified steps are aggregated at the host level, filtered using thresholds, and correlated through time-based depth-first traversal to reconstruct multi-step attack chains. The method relies on IP addresses and port number information, which limits its generalisation across different network environments. The highest  achieved results are 92.65 \% 99.23 \% 81.12 \% 89.27 \%  and 12.107 Accuracy, Recall, Precision, F1-Score and Spend time(s) respectively on dapt2020 dataset and 99.58 \% 98.20\% 89.66\% 93.74 \% Accuracy, Recall, Precision, and F1-Score respectively on UNSW-NB15 dataset.

%\subsubsection*{Hybrid}
Wang et al.\cite{Wang2023HybridIDS} proposed a two-stage hybrid intrusion detection framework that combines a Random Forest (RF) classifier and an Autoencoder (AE). The RF first identifies suspicious network traffic based on its predicted attack probability, while the AE, trained on normal traffic, analyses RF-identified instances using reconstruction error to reduce false positives and improve the detection of potentially unknown attacks. The approach is evaluated on the BoT-IoT and CSE-CIC-IDS2018 datasets, achieving an F1-score of 95.90\% on BoT-IoT and 99.72\% on CSE-CIC-IDS2018. However, both benchmark datasets have documented limitations that are relevant to interpreting these results. CSE-CIC-IDS2018 has been reported to contain noise, duplicate records, missing values, and infinite values, requiring additional data-cleaning procedures in subsequent studies. BoT-IoT is also characterised by severe class imbalance, with normal traffic substantially underrepresented relative to attack traffic, which can bias detection results toward majority attack classes. While the paper does not specifically describe the features selected, it mentions that categorical features were encoded and maintained as numerical features. Numerical features for these datasets comprise statistical and behavioural representations. 

Xie and Liu \cite{Xie2026HybridGNNTransformer} proposed a supervised machine learning model that combines Graph Neural Networks (GNN), a Transformer, and a Kolmogorov–Arnold Network (KAN). The method uses the 42 standard UNSW-NB15 input features, which include traffic statistics, connection characteristics, and categorical attributes such as protocol, service, and state. The categorical features have been encoded, and the data are normalised. Each feature has been zero-padded to 64 values and reshaped into an 8×8 grayscale image, from which 20 GLCM texture features are extracted and fused with the original traffic features and Borderline-SMOTE techniques are used to augment underrepresented attack classes. While the approach combines conventional traffic features with derived image-based features, the grayscale representation is generated directly from the same 42 traffic features, meaning the two feature representations are not independent sources of information. Furthermore, the use of Borderline-SMOTE can influence the reported classification performance, particularly for the underrepresented attack classes. The evaluation was conducted independently on multiple datasets, including UNSW-NB15, IEC61850, and DAPT2020, achieving 99.24\% accuracy with the classification of GNN and transformer components.

Xie et al. \cite{Xie2025Traffic2Chain} proposed a three-stage framework for covert multi-step attack detection. First, real-time single-step detection monitors network traffic and generates alerts based on pre-defined rules. The subsequent stages cluster and correlate the generated alerts to reconstruct multi-step attack chains. While this is interesting work, it is not directly comparable to our approach because its initial attack detection relies on pre-defined rules rather than a learned model that derives attack representations directly from network traffic. Consequently, its ability to detect previously unseen network attack behaviours is constrained by the coverage of the predefined rules. The experimentation was done independently on multiple datasets, including DAPT2020, UNRAVELED and DARPA, achieving the highest score: an F1-score of 98.36\% on the UNRAVELED dataset. The model was tested for several months in a live production environment. However, these results are not directly comparable to our detection task, as its initial attack identification relies on predefined rules, while the subsequent learning components operate on already generated alerts.

Maindargi et al. \cite{Maindargi} proposed an XGBoost method trained using the dapt2020 \cite{dapt2020} dataset. The study adopts a hybrid feature representation that integrates statistical and behavioural characteristics with connection-specific attributes. Statistical features, including counts, mean, and standard deviation, capture broader traffic behaviour, while connection-specific features, such as source-port information, characterise individual network connections. The features were reduced from the default cicflometer (82) to 20. The classification was done using supervised XGBoost, achieving an F1-score of 0.9136. Although connection-specific and statistical features can provide strong discriminatory information, their characteristics may be closely tied to a particular network configuration or traffic context. Consequently, features that perform well in one environment may not provide the same level of discrimination in another. The author does not show where noise within the dapt2020 dataset has been handled before training. The method was not tested against cross-environment and traffic size scalability.

\section{Proposed Method }

\begin{figure*}[b]
    \centering
    \includegraphics[width=0.55\linewidth]{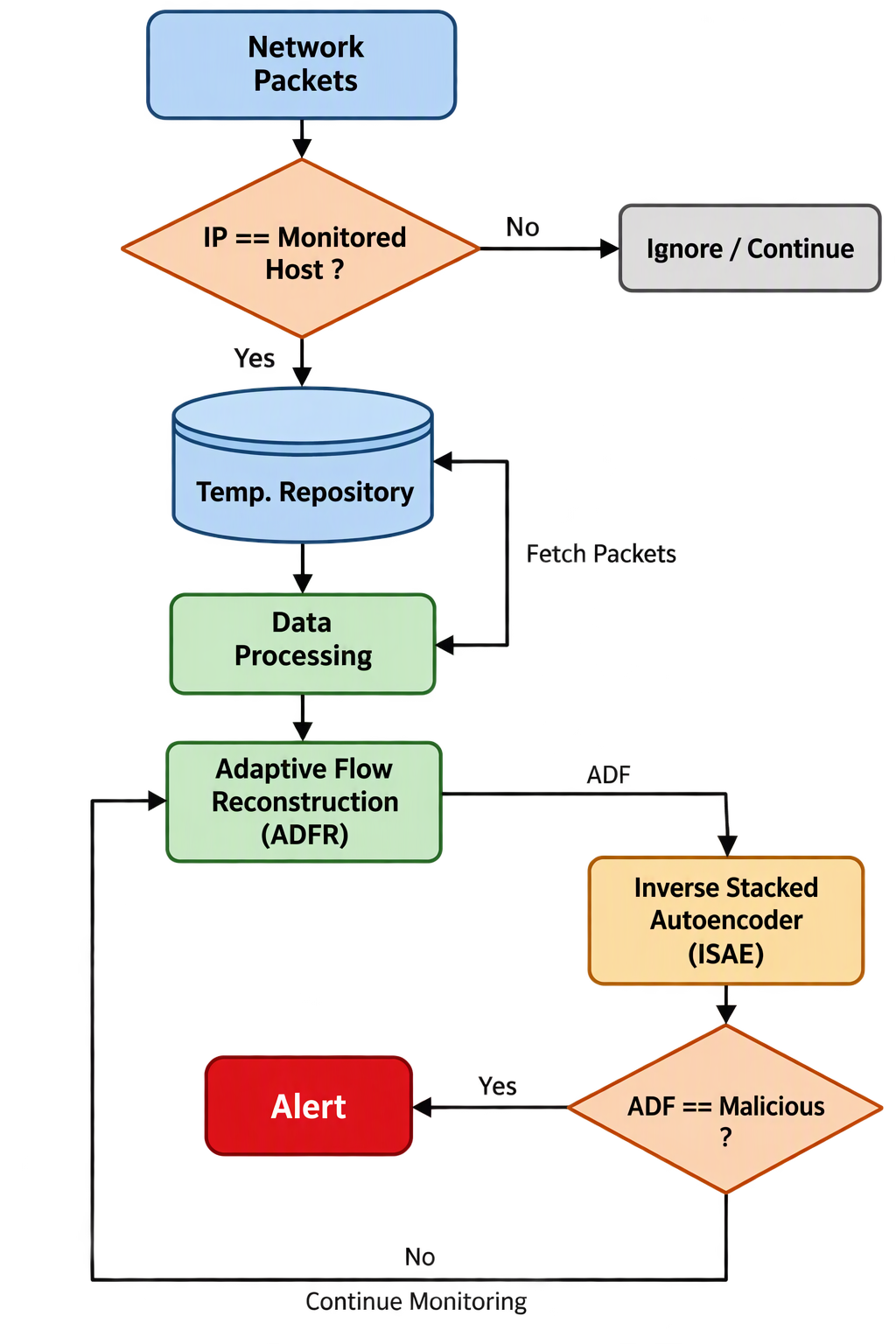}
    \caption{ADFR-Based Framework}
    \label{fig:framework}
\end{figure*}

The proposed framework relies on novel \textbf{Adaptive Flow Reconstruction (ADFR)} techniques and an \textbf{inverse Stacked Autoencoder (iSAE)} anomaly detection model. From a working perspective, as depicted in Fig. \ref{fig:framework}, the system continues to monitor network traffic for packets that match the monitored hosts, then saves the matched packets in a temporary repository. The processing module then regularly fetches packets from the repository and transforms them into a format suitable for analysis. Next, the packet header information is used to reconstruct the flows and extract features. Finally, the flow instance is tested on the SAE model for decision. If the flow is found malicious, an alert is raised, and the system continues with the next flows.

\subsection{Network Traffic Collection and Processing}

Originally, the network traffic is captured in \texttt{PCAP (.pcap)} format. Therefore, we parse the PCAP data and extract relevant packet-level information into a structured \texttt{CSV} format suitable for subsequent analysis and machine learning. Since our framework is specifically designed for the \texttt{TCP} protocol, only packets associated with TCP traffic are retained during the parsing process. The choice of this Layer 4 protocol is because it is application-independent, making the model work in encrypted and unencrypted network traffic. 

Initially, we extract a set of basic header and packet-level features, including the timestamp (\texttt{time}), source IP address (\texttt{src\_ip}), destination IP address (\texttt{dst\_ip}), source port (\texttt{src\_port}), destination port (\texttt{dst\_port}), TCP flags (\texttt{flags}), sequence number (\texttt{seq}), acknowledgment number (\texttt{ack}), packet length (\texttt{length}), TCP window size (\texttt{window\_size}), maximum segment size (\texttt{mss}), and TCP timestamp information, including the timestamp value (\texttt{tcp\_timestamp\_value}) and timestamp echo reply (\texttt{tcp\_timestamp\_echo}). The basic packet-level features support host role and traffic direction identification, flow reconstruction and flow-level feature engineering phases.

\subsection{Adaptive Flow Reconstruction (ADFR)}
\label{sec:host_role}
\begin{figure*}[b]
    \centering
    % Left Figure
    \begin{subfigure}[b]{0.48\textwidth}
        \centering
        \includegraphics[width=\textwidth]{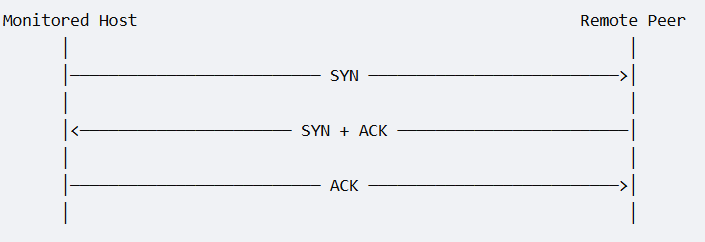} % Replace with your image file
        \caption{Monitored Host plays Client Role (HCS).}
        \label{fig:left-side}
    \end{subfigure}
    \hfill % Adds horizontal space between the figures
    % Right Figure
    \begin{subfigure}[b]{0.48\textwidth}
        \centering
        \includegraphics[width=\textwidth]{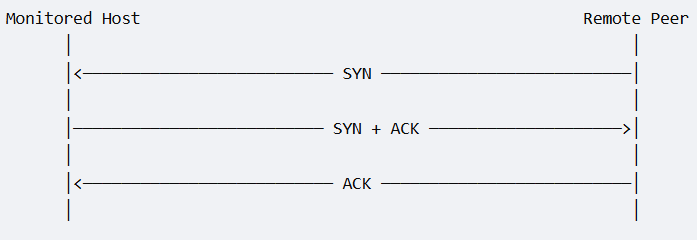} % Replace with your image file
        \caption{Monitored host plays Server role (HSS)}
        \label{fig:right-side}
    \end{subfigure}
    
    \caption{Comparison of TCP Handshake connection initiation paths.}
    \label{fig:host-role}
\end{figure*}

Unlike conventional flow reconstruction approaches, where the forward
and backward directions are determined from the initial direction of a
flow and remain fixed throughout its reconstruction, our framework
introduces an \textbf{Adaptive Flow Reconstruction (ADFR)} mechanism.
ADFR first determines the role of the monitored host for each TCP
connection from the initial SYN packet and subsequently reconstructs
the flow according to this connection-specific role as depiced in Fig.~\ref{fig:left-side} and Fig.~\ref{fig:right-side}.Consequently,
the monitored host can act as the client side ( HCS) for one
connection and the server side for another (HSS), rather than being assigned
a fixed role across all connections. 

As depiced in equation \ref{eq:hostrole}, for each TCP connection $C$, the host role
is identified by examining the first TCP packet containing a
\texttt{SYN} flag without an \texttt{ACK} flag. This packet represents
the initial connection request and is therefore used to determine the
initiator of the connection.

Let $P_{\mathrm{SYN}}$ denote the first TCP packet in connection $C$
satisfying the condition $\texttt{SYN}=1$ and $\texttt{ACK}=0$. If the
source IP address of $P_{\mathrm{SYN}}$ matches the IP address of the
monitored host, the monitored host is assigned the
\textbf{Host Client Side (HCS)} role. Conversely, if the destination IP
address of $P_{\mathrm{SYN}}$ matches the monitored host, the host is
assigned the \textbf{Host Server Side (HSS)} role for that connection.

Formally, the role of the monitored host $H$ for connection $C$ is
defined as:
\begin{equation}
\label{eq:hostrole}
R(H,C) =
\begin{cases}
\mathrm{HCS}, & \text{if } src(P_{\mathrm{SYN}}) = IP_H,\\
\mathrm{HSS}, & \text{if } dst(P_{\mathrm{SYN}}) = IP_H,\\
\mathrm{Unknown}, & \text{otherwise}.
\end{cases}
\end{equation}

Connections for which the monitored host cannot be assigned either
the HCS or HSS role are classified as \textbf{Unknown} and are excluded
from subsequent flow reconstruction. This connection-dependent
approach ensures that the host role is determined from the actual TCP
connection establishment process rather than being assigned globally
to the monitored host. Consequently, the same host may assume different
roles across different connections. The direction of the traffic depends on whether the monitored host is acting as the client or the server. When the monitored host is in HCS mode, traffic from the host to the remote host is considered Forward, while traffic in the opposite direction is Backward. When the monitored host is in HSS mode, the directions are reversed.

\subsection{Features Engineering}
Using the basic features extracted as part of pcap format conversion tasks and the AFR flows identification and reconstruction as explained above, we were able to compute new behavioural features that support our framework. 

Our design minimises the model's dependence on traffic distributions
and characteristics that may be specific to a particular dataset,
network environment, or testbed. Instead, the model relies on
behavioural features designed to capture characteristics of the
communication process that are less dependent on the statistical
properties of a specific environment. This design aims to improve the
robustness and environment-neutral generalisation of the resulting
model. So the proposed model does not directly use conventional statistical features, such as packet counts, packet sizes, mean, variance, or standard deviation, as predictive features. However, they have been extracted as intermediate information required for the computation of the proposed behavioural features.

%\subsubsection*{Packet and Bytes Statistics}

\subsubsection*{First Payload Direction (FPD) }
In a TCP communication, straight after the handshake is complete, one of the peers starts sending data to the other. In web technology, normally the client is expected to send the first payload requesting a web page, then the server starts responding. However, that is not always the case. For example, in stageless webshell and other general applications, the web server sends out the first payload to the client. So this feature tells us if the first payload came from the forward or backward host, so we convert it to binary, meaning 1 when it is in the forward direction and 0 when it is not.

\subsubsection*{Time To Response Byte (TTRB)}
Time To Response Byte measures the delay between receiving a request and receiving the first response byte from the server. This delay may be caused by network latency or server-side sleep settings. From a web shell attack perspective, the attacker may explicitly delay execution of shell script lines to escape some detections.

\begin{equation}
TTRB=t_{payload}-t_{SYN}
\end{equation}

Otherwise,

\begin{equation}
TTRB=t_{payload}-t_{SYNACK}.
\end{equation}

\subsubsection*{Duration}
This feature category includes the overall connection duration as well as direction-specific duration features. The forward and backward durations represent the time taken to complete payload delivery in the forward and backward directions, respectively.

\subsubsection*{Host role}
As discussed earlier, this feature tells if the monitored host in this connection was playing the HCS or HSS role.

\subsubsection*{long-lived-low-volume-factor (lllf)}
This feature measures how long a connection remains active while transmitting a low volume of data. It helps identify connections that stay open for a long period but exchange only a small amount of traffic. For instance, persistent command-and-control channels often remain active for extended periods while exchanging only small amounts of data. To characterise this behaviour, we calculate the Long-Lived Low-Volume Factor (LLLVF) for forward and backward traffic:

\begin{equation}
LLLVF=
\frac{\ln(1+Duration)}
{1+\ln(1+ByteRate)}
\end{equation}

where

\begin{equation}
ByteRate=
\frac{Bytes}{Duration}.
\end{equation}

\subsubsection*{Single Segment delivery flag }

\begin{figure*}
    \centering
    \includegraphics[width=1.0\linewidth]{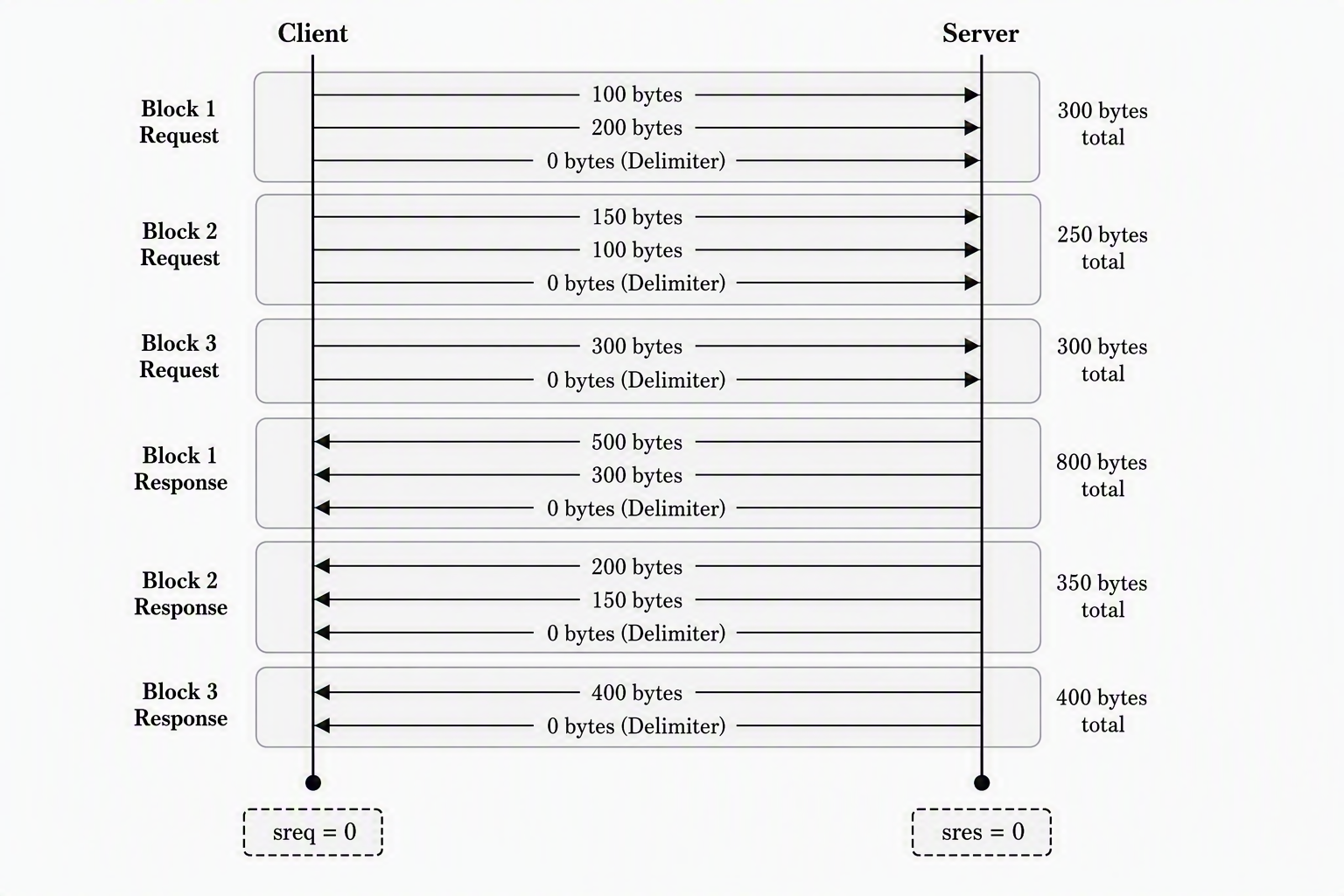}
    \caption{Segment Delivery window  Example}
    \label{fig:4}
\end{figure*}

This binary feature determines whether the flow contains a single segment of payload data sent (-ssreq) or received (-ssresp) within a delivery window. A delivery window is a sequence of consecutive TCP segments carrying non-zero payloads. It terminates when a TCP packet without payload interrupts the transmission. Each delivery window therefore represents one continuous transmission burst. When it contains only one segment, it is referred to as a single-segment delivery; otherwise, it is considered a multi-segment delivery. As shown in Fig.~\ref{fig:4}, the client-to-server traffic contains three delivery windows (bursts). The first two bursts each contain two payload segments, while the third burst contains only one payload segment. A similar pattern occurs in the server-to-client response direction. 

This behaviour matters because a malicious client is likely less active compared to normal users. When compared with roles and direction behaviours, we computed many other features as summarised in Table~\ref {tab:hsw_hcs_feature}.

Based on this 

\begin{table*}[htbp]
\centering
\small
\begin{tabularx}{\textwidth}{c l X l}
\hline
\textbf{No.} & \textbf{Feature} & \textbf{Description} & \textbf{Type} \\
\hline
1  & \texttt{host\_role} 
   & Role of the monitored host in the connection, either Host Client Side (HCS) or Host Server Side (HSS)
   & Categorical \\

2  & \texttt{first\_payload\_source} 
   & Source of the first payload observed in the reconstructed flow
   & Categorical \\

3  & \texttt{TTRB} 
   & Time To Response Burst, representing the temporal behavior between the initial request and the corresponding response burst
   & Numerical \\

4  & \texttt{connection\_duration} 
   & Duration of the reconstructed network connection from its beginning to its termination
   & Numerical \\

5  & \texttt{forward\_lllvf} 
   & Long-Lived Low-Volume Factor (LLLVF) computed for the forward direction
   & Numerical \\

6  & \texttt{backward\_lllvf} 
   & Long-Lived Low-Volume Factor (LLLVF) computed for the backward direction
   & Numerical \\

7  & \texttt{com\_int\_ratio} 
   & Communication Intensity Ratio, characterising the relative communication intensity between the two directions
   & Numerical \\

8  & \texttt{com\_int\_asy} 
   & Communication Intensity Asymmetry between the forward and backward directions
   & Numerical \\

9  & \texttt{dur\_as} 
   & Duration Asymmetry between the forward and backward communication directions
   & Numerical \\

10 & \texttt{hsw\_sbreq\_flag} 
   & Single Burst Request (SBREQ) flag for the Host Server Side (HSS) role
   & Boolean \\

11 & \texttt{hsw\_sbrp\_flag} 
   & Single Burst Response (SBRP) flag for the Host Server Side (HSS) role
   & Boolean \\

12 & \texttt{hcs\_sbreq\_flag} 
   & Single Burst Request (SBREQ) flag for the Host Client Side (HCS) role
   & Boolean \\

13 & \texttt{hcs\_sbrp\_flag} 
   & Single Burst Response (SBRP) flag for the Host Client Side (HCS) role
   & Boolean \\
\hline
\end{tabularx}
\caption{Behavioral features used for anomaly-detection model training and evaluation.}
\label{tab:training_features}
\end{table*}

\begin{table*}[htbp] \centering \caption{ADFR Features not used for model training} \label{tab:excluded_features} \small \begin{tabularx}{\textwidth}{c >{\ttfamily\small\arraybackslash}p{0.38\textwidth} X} \hline \textbf{No.} & \rmfamily\textbf{Feature} & \textbf{Description} \\ \hline 1 & connection\_id & Unique identifier assigned to each reconstructed connection \\ 2 & monitored\_host\_ip & IP address of the monitored host \\ 3 & monitored\_host\_port & Port number of the monitored host \\ 4 & remote\_peer\_ip & IP address of the remote communication peer \\ 5 & remote\_peer\_port & Port number of the remote communication peer \\ 6 & host\_role & Role of the monitored host in the connection \\ 7 & forward\_bytes & Total number of bytes transmitted in the forward direction \\ 8 & backward\_bytes & Total number of bytes transmitted in the backward direction \\ 9 & forward\_packets & Number of packets transmitted in the forward direction \\ 10 & backward\_packets & Number of packets transmitted in the backward direction \\ 11 & forward\_duration & Activity duration of the forward direction \\ 12 & backward\_duration & Activity duration of the backward direction \\ 13 & connection\_duration & Overall duration of the reconstructed connection \\ 14 & hsw\_sbreq\_delivery\_count & SBREQ delivery count for the HSS role \\ 15 & hsw\_sbreq\_segment\_count & SBREQ segment count for the HSS role \\ 16 & hsw\_sbreq\_first\_segments & Number of first SBREQ segments for the HSS role \\ 17 & hsw\_sbreq\_total\_bytes & Total SBREQ bytes for the HSS role \\ 18 & hsw\_sbresp\_delivery\_count & SBRESP delivery count for the HSS role \\ 19 & hsw\_sbresp\_segment\_count & SBRESP segment count for the HSS role \\ 20 & hsw\_sbresp\_first\_segments & Number of first SBRESP segments for the HSS role \\ 21 & hsw\_sbresp\_total\_bytes & Total SBRESP bytes for the HSS role \\ 22 & hcs\_sbreq\_delivery\_count & SBREQ delivery count for the HCS role \\ 23 & hcs\_sbreq\_segment\_count & SBREQ segment count for the HCS role \\ 24 & hcs\_sbreq\_first\_segments & Number of first SBREQ segments for the HCS role \\ 25 & hcs\_sbreq\_total\_bytes & Total SBREQ bytes for the HCS role \\ 26 & hcs\_sbresp\_delivery\_count & SBRESP delivery count for the HCS role \\ 27 & hcs\_sbresp\_segment\_count & SBRESP segment count for the HCS role \\ 28 & hcs\_sbresp\_first\_segments & Number of first SBRESP segments for the HCS role \\ 29 & hcs\_sbresp\_total\_bytes & Total SBRESP bytes for the HCS role \\ \hline \end{tabularx} \end{table*}
%\subsection{Monitored Host Service Flow (MHSF)}
\subsubsection*{Communication Intensity}
\label{sec:communication_intensity}

These features characterise the intensity of bidirectional
communication using packet-level information from the reconstructed
flow. Let $N_f$ and $N_b$ denote the number of packets transmitted in
the forward and backward directions, respectively.

The \textit{Communication Intensity Ratio} ($CIR$) is defined as:

\begin{equation}
CIR =
\frac{N_f + \epsilon}
     {N_b + \epsilon},
\end{equation}

where $\epsilon$ is a small constant introduced to avoid division by
zero. The $CIR$ captures the relative intensity of packet exchange
between the two directions. A value close to $1$ indicates a balanced
communication pattern, whereas values substantially greater or smaller
than $1$ indicate that one direction carries more packets than the
other.
\subsubsection*{Communication Intensity Asymmetry}

This feature quantifies the degree of imbalance in packet exchange between the forward and
backward directions of a reconstructed flow. Let $N_f$ and $N_b$
denote the number of packets in the forward and backward directions,
respectively. The feature is defined as:

\begin{equation}
CIA =
\frac{|N_f-N_b|}
     {N_f+N_b+\epsilon},
\end{equation}

where $\epsilon$ is a small constant introduced to avoid division by
zero. A value close to $0$ indicates a symmetric communication pattern,
whereas a value approaching $1$ indicates highly asymmetric packet
exchange.

The $CIA$ feature does not use the raw packet counts directly as model
features. Instead, it transforms the directional packet information
into a normalised behavioural characteristic that captures the relative
imbalance of communication between the two directions. This allows the
model to characterise communication behaviour while reducing its
dependence on the absolute traffic volume of a particular environment.

\subsubsection*{Duration Asymmetry}
\label{sec:temporal_asymmetry}

In addition to communication intensity, this feature characterises
the temporal behaviour of the two communication directions. Let $D_f$
and $D_b$ denote the activity durations of the forward and backward
directions, respectively. The \textit{Duration Asymmetry} ($DA$) is
defined as:

\begin{equation}
DA =
\frac{|D_f-D_b|}
     {D_f+D_b+\epsilon}.
\end{equation}

The $DA$ feature measures the relative difference between the temporal
activity of the two directions. A value close to $0$ indicates similar
activity durations, whereas a value approaching $1$ indicates strong
temporal asymmetry between the two directions.

The temporal asymmetry feature complements the communication intensity
features by capturing differences in the temporal behaviour of the
communication directions rather than their packet volume.

\subsection{inverse Stacked Autoencoder (iSAE)}

Anomaly detection is widely adopted in machine learning-based NIDS because it can learn from a single class, which is particularly useful when comprehensive labels for all network attacks are difficult to obtain. In this study, we adopt an inverse one-class approach by training the models on malicious network traffic to learn attack-specific characteristics and identify deviations from these learned patterns. We evaluated One-Class SVM (OCSVM), Isolation Forest (IF), Local Outlier Factor (LOF), and Stacked Autoencoder (SAE) under the same experimental conditions, with SAE achieving the best overall performance among the evaluated approaches.

A Stacked Autoencoder (SAE) is a deep learning technique that uses unsupervised artificial neural networks to learn meaningful representations of data. The autoencoder process consists of three main parts: the encoder, which ingests the input data and extracts important features; the hidden or latent representation, which provides a compressed representation of the learned features; and the decoder, which reconstructs the original input from this representation. By stacking multiple encoder and decoder layers, a Stacked Autoencoder can learn increasingly complex and hierarchical features from the input data. The network is trained by minimising the difference between the original input and the reconstructed output~\cite{towardsdatascience_stacked_autoencoders}.

By default, any anomaly detection model, including SAE are trained primarily on normal patterns to learn a normal baseline and subsequently identify deviations from this learned baseline as potential anomalies. However, from an NIDS perspective, the setup does not fit very well. Normal network traffic is highly dynamic and strongly dependent on the characteristics of the deployment environment, making it difficult to construct a baseline that generalises across networks. In contrast, malicious traffic is rare in production environments, yet offensive tools performing similar activities often generate comparable signals. For example, one attacker may use Nikto while another uses OWASP ZAP; although these tools differ in implementation, both conduct web‑application scanning and therefore exhibit similar flow‑level characteristics. This indicates that malicious activities tend to produce recurring behavioural patterns across tools and attack instances.

For this reason, rather than attempting to model normal traffic which may be tightly coupled to a specific environment, we train the anomaly‑detection models on malicious traffic to capture these recurring behavioural patterns. When the model is subsequently exposed to traffic from other environments, flows that deviate from the learned malicious characteristics are identified as normal. 
This inversion of the usual anomaly‑detection paradigm enables us to evaluate detection capability across heterogeneous operational environments and has been previously explored in the literature such as \cite{hwang2020oneclass}. Inverse training enables us to evaluate the classifier against benign traffic collected from an external environment without requiring additional retraining. If the model consistently labels such external benign flows as normal, it indicates that the learned decision boundaries are not tightly coupled to the original testbed conditions.

\section{Experimentation} \label{experimentation}
In this section, we discuss the steps and techniques used to implement, test, and evaluate the proposed framework and achieve the overall objective of this research. The experimental methodology follows five main stages: Dataset Acquisition, Dataset Preparation, Feature Selection, Noise Reduction, Malicious Traffic Domain Profiling, and Model Training and Evaluation.

\subsection{Datasets Acquisition}
This study employs four datasets: one dataset is used for model training, the second is used for evaluation on unseen instances of the same dataset1, and datasets 3 and 4 are used for cross-environment evaluation. The training dataset (dataset1) and the testing dataset (dataset2) are derived from the main benchmark dataset, whereas datasets 3 and 4 are completely independent and originate from separate sources. This setup enables evaluation of the model under both in-distribution and cross-environment settings, allowing its generalisation capability to be assessed beyond the characteristics of the benchmark dataset.

To establish a benchmark dataset, we searched using the keyword Advanced Persistent Threat dataset, which returned multiple references with DAPT2020  \cite{dapt2020} and UNRAVELED \cite{Myneni2023Unraveled} consistently appearing at the top. DAPT2020 was selected as the primary source of samples for the first and second datasets because it has been widely adopted in recent APT detection studies, providing a common evaluation setting for comparing the proposed approach with existing methods. The third dataset used is CTU‑IDSEVAL‑6\cite{Garcia2026CTUIDSEVAL6}, developed by the Stratosphere Laboratory at the Czech Technical University in Prague. The fourth dataset is CICIDS2017~\cite{cicids2017}, developed by the Canadian Institute for Cybersecurity.

\subsection{Dataset Preparation}

The DAT2020 dataset is provided in two formats: raw PCAP files and CSV files processed using CICFlowMeter. Since our proposed method does not rely on CICFlowMeter-derived features, the raw PCAP files are processed using ADFR techniques to generate the required flow-level representations. The resulting flows are then labelled according to the attack stage associated with the corresponding original PCAP capture: Monday (Normal), Tuesday (Reconnaissance), Wednesday (Foothold Establishment), Thursday (Lateral Movement), and Friday (Data Exfiltration).

However, the attack stage assigned to each daily capture does not necessarily imply that every flow within that capture is malicious. Each daily capture may contain both benign and malicious traffic. To address this issue, the dataset authors employed additional intrusion detection tools, such as Snort, to assist in identifying and labelling individual flows. Assuming that the labels provided in the authors' CSV files are accurate, we use these labels as the reference for labelling the corresponding ADFR-generated flows.

Specifically, for each attack-stage capture, we first identify the flows labelled as normal/benign in the original labelled CSV file. The remaining flows are considered malicious for that particular capture stage. We then extract the connection identities of these malicious flows and use them as references for matching against the flows generated from the corresponding raw PCAP file using ADFR. Only ADFR flows whose connection identities match those identified as malicious in the original labelled dataset are retained and assigned the corresponding malicious label. Flows generated by ADFR that do not match any of the identified malicious connections are discarded.

This process ensures that the final ADFR-based dataset preserves the flow-level labels established by the original dataset while avoiding reliance on CICFlowMeter-derived features. It also prevents the assumption that all traffic within an attack-stage capture is inherently malicious. 

CTU‑IDSEVAL‑6 is a labelled network‑traffic dataset designed for intrusion‑detection evaluation. It contains six captures representing diverse behaviours, including one benign‑user capture, two malware‑related captures, and three port‑scan captures \cite{Garcia2026CTUIDSEVAL6}. For our inverse semi-supervised anomaly detection model, we downloaded benign-user  PCAP files and processed them with ADFR, resulting in 699 benign flows.

CICIDS2017 is a labelled network traffic dataset available in both CSV and PCAP formats. It consists of five days of network traffic, including benign (normal) traffic and various network attacks. In this study, only the benign traffic is used to represent normal network behaviour. According to the dataset paper, the Monday capture contains only benign activities, while attacks were introduced on subsequent days. As our proposed method operates on known and monitored hosts, we restrict the traffic to packets associated with the victim servers, identified by the private IP addresses 192.168.10.50 and 192.168.10.51, and their external peers, then process them with ADFR, resulting in 8491 benign flows.

\subsection{Noise Reduction}

Low‑level activities such as port scanning exhibit deterministic, high‑signal characteristics that are reliably detected using lightweight rule‑based or statistical methods. Applying ML/DL to these behaviours provides no practical benefit and may introduce unnecessary complexity, model drift, and false positives. ADFR technique naturally segregates connections with these highly distinctive flow characteristics; however, we do not present this as a research contribution, since port‑scan detection is already comprehensively addressed by existing industry solutions. Instead, we leverage this capability to identify and isolate such flows so that the learning components can concentrate on behaviours that genuinely require modelling flows associated with complex activity.

The ADFR technique reconstructs flows corresponding to valid connections, meaning those that successfully complete the TCP three‑way handshake. From an attack perspective, an uncompleted handshake is often indicative of TCP SYN‑scan behaviour; however, it may equally represent a benign but simply refused connection. In both cases, such flows do not carry meaningful behavioural information and therefore offer no value for modelling.  Such HCS traffic flows have no observed TTRB or payload, have zero forward and backward bytes, and exhibit minimal packet activity. The final ML-ready dataset as a result of this process includes 735 benign and 6707 malicious flows.

\subsection{Features Selection}
We used Principal Component Analysis (PCA) as an analytical tool to evaluate the contribution and relevance of the candidate behavioural features. PCA is a dimensionality-reduction technique that transforms a set of potentially correlated features into a smaller set of orthogonal principal components that capture the dominant sources of variance in the data~\cite{pca}. In this work, however, PCA was not used to directly reduce the feature space or replace the original features with principal components. Instead, it was used to examine how the candidate behavioural features contribute to the principal components and, consequently, to identify features that capture meaningful variation in network traffic.

The PCA analysis was performed in conjunction with manual feature inspection. Features that did not represent meaningful behavioural characteristics of network communications, such as identifiers or other non-behavioural attributes, were excluded manually. This combined approach allowed us to reduce unnecessary and potentially redundant variables while preserving the behavioural characteristics most relevant to the detection task. Importantly, the final model is trained using the original behavioural features rather than the PCA-transformed components, thereby maintaining the interpretability of the input variables. Based on this analysis, the final model uses ten behavioural features, including \texttt{host\_role}, \texttt{first\_payload\_source},
\texttt{TTRB}, \texttt{forward\_lllvf},
\texttt{backward\_lllvf},
\texttt{hsw\_sbresp\_flag}, \texttt{hsw\_sbreq\_flag}, \\
\texttt{hcs\_sbresp\_flag}, \texttt{com\_int\_asy}, and
\texttt{hcs\_sbreq\_flag}

\subsection{Pre-training: Treating Behavior Overlap }

 APT campaigns typically involve multiple coordinated activities, ranging from early‑stage reconnaissance to the pursuit of diverse operational objectives. Taking the DAPT 2020 project as an example, different tools such as port scanners and reverse shells were employed across distinct phases of the campaign. Although these tools serve different purposes, they often generate traffic exhibiting similar behavioural characteristics, merely occurring on different days or at different stages of the intrusion. As a result, if a model is trained solely on isolated flow instances, there is a significant risk that flows from different stages will overlap in feature space, making it difficult for the classifier to distinguish between benign and malicious activity with confidence~\cite{Xie2022Overlapping}.

To reduce this overlap, we use \textbf{Quality Threshold (QT)} clustering of malicious attack flows to identify behaviorally similar attack flows and group them by attack domain profiles. QT clustering (Quality Threshold clustering) technique. It groups data points based on their pairwise distances. Unlike algorithms that require a predefined number of clusters, QT clustering forms clusters by repeatedly identifying the largest possible group of points whose mutual distances fall within a user‑defined threshold. Each cluster is built by selecting a candidate point, gathering all points within the specified radius, and retaining the candidate that yields the highest‑quality cluster—typically the one with the greatest number of members\cite{qtclustering}.

As depicted in Algorithm \ref{alg:qt_clustering}, we feed into QT the dataset of malicious flows $X$, the distance threshold $t$, and the minimum cluster/profile size $s$. Initially, all data points (rows) are eligible centroids. At the first iteration, the distance between each eligible centroid and all other eligible data points is computed. For each centroid $i$, a neighbourhood $N_i$ is then formed by including the data points whose distance from $x_i$ is within the threshold $t$. The centroid with the largest neighbourhood is selected as the representative centroid for the current profile. If the selected neighbourhood contains at least $s$ data points, all points within this neighbourhood are assigned to the current profile and removed from the set of eligible points. The profile index is then incremented, and the same procedure is repeated using the remaining eligible data points. The process continues until fewer than $s$ eligible data points remain or the largest neighbourhood contains fewer than $s$ points. Any data points that remain unassigned are considered outliers; therefore, not assigned to a valid malicious-flow profile.

\subsubsection{Distance Threshold} APT campaigns are commonly characterized by four major stages: reconnaissance, foothold establishment, lateral movement, and objective execution. Since each stage may exhibit distinct behavioural patterns, malicious flows often form locally dense groups corresponding to similar operational activities. To estimate this local density and derive an appropriate QT clustering threshold, the distance to the fourth nearest neighbour is considered for each flow. 

The fourth nearest neighbour was selected to approximate the minimum local support required for a flow to be considered representative within a dataset containing behaviours associated with four APT stages. By considering a neighbourhood larger than the immediate nearest neighbours, the resulting threshold becomes less sensitive to noise while remaining sufficiently local to preserve behavioural distinctions among attack stages.

For each flow $x_i$, the distance to its fourth nearest neighbour is computed and denoted by $d_i^{(4)}$. The QT distance threshold $t$ is then calculated as \begin{equation} t = \frac{1}{N}\sum_{i=1}^{N} d_i^{(4)}, \label{eq:qt_threshold} \end{equation} where $N$ is the total number of flows. The resulting threshold represents the average neighbourhood radius required for flows exhibiting similar behavioural characteristics to be grouped into the same cluster and is used in Clustering algorithm \ref{alg:qt_clustering}.
\begin{equation}
t_{\mathrm{}} = 0.313497.
\end{equation}
\begin{algorithm}[t]
\caption{Deep Flows Profiling}
\label{alg:qt_clustering}
\begin{algorithmic}[1]

\Require Malicious-flow dataset
$X=\{x_1,\ldots,x_N\}$, distance threshold $t$,
minimum cluster/profile size $s$
\Ensure Cluster labels $C=\{c_1,\ldots,c_N\}$

\State Initialize $c_i \gets -1$ for all $i$
\State $R \gets \{1,\ldots,N\}$
\State $q \gets 0$

\While{$|R| \geq s$}

    \ForAll{$i \in R$}
        \State Compute $d(x_i,x_j)$ for all $j \in R$
        \State $N_i \gets
        \{j \in R : d(x_i,x_j) \leq t\}$
    \EndFor

    \State $i^* \gets
    \arg\max_{i \in R}|N_i|$

    \If{$|N_{i^*}| < s$}
        \State \textbf{break}
    \EndIf

    \ForAll{$j \in N_{i^*}$}
        \State $c_j \gets q$
    \EndFor

    \State $R \gets R \setminus N_{i^*}$
    \State $q \gets q+1$

\EndWhile

\State \Return $C$

\end{algorithmic}
\end{algorithm}

In the benchmark dataset, the data exfiltration stage has the fewest samples (15) among other stages. In order to give that stage a chance to form its complete cluster, we set $s=15$ as the minimum cluster size. That means, as long as the remaining dataset at each iteration has samples greater than or equal to 15, the algorithm attempts to extract a new cluster. The result of this process is 12 valid clusters and 2 instances as outliers.

\begin{table*}[htbp] \centering \footnotesize \setlength{\tabcolsep}{2pt} \caption{Clustering Results} \label{tab:qt_cluster_sizes} \begin{tabular}{l|r|rrrrrrrrrrrr|r} \hline & & \multicolumn{12}{c|}{\textbf{QT Clusters}} & \\ \cline{3-14} \textbf{APT Stage} & \textbf{Outliers} & \textbf{*A} & \textbf{B} & \textbf{C} & \textbf{D} & \textbf{E} & \textbf{F} & \textbf{G} & \textbf{H} & \textbf{*J} & \textbf{K} & \textbf{L} & \textbf{M} & \textbf{Total} \\ \hline Reconnaissance & 0 & 2181 & 0 & 0 & 0 & 0 & 0 & 0 & 0 & 0 & 0 & 0 & 0 & 2181 \\ Foothold Establishment & 2 & 1751 & 2450 & 26 & 26 & 26 & 26 & 26 & 23 & 0 & 0 & 12 & 12 & 4378 \\ Lateral Movement & 0 & 99 & 0 & 0 & 0 & 0 & 0 & 0 & 0 & 7 & 21 & 7 & 0 & 134 \\ Data Exfiltration & 0 & 0 & 0 & 0 & 0 & 0 & 0 & 0 & 3 & 11 & 0 & 0 & 0 & 14 \\ \hline \textbf{Total} & \textbf{2} & \textbf{4031} & \textbf{2450} & \textbf{26} & \textbf{26} & \textbf{26} & \textbf{26} & \textbf{26} & \textbf{26} & \textbf{18} & \textbf{21} & \textbf{19} & \textbf{12} & \textbf{6707} \\ \hline \end{tabular} \end{table*}

As summarised in Table~\ref{tab:qt_cluster_sizes}, the distribution of attack-stage activities across the QT clusters reveals varying degrees of behavioural concentration and diversity. Because QT clustering groups flows according to behavioural similarity rather than attack-stage labels, a single cluster may contain activities originating from multiple stages of the APT lifecycle.

Reconnaissance activities are highly concentrated in QT Cluster A, with 2,181 observations and no representation in the remaining clusters, suggesting that reconnaissance exhibits a relatively distinctive behavioural pattern. Foothold Establishment activities are more diverse, being distributed across several QT clusters. Although QT Cluster B contains the largest concentration of Foothold Establishment flows (2,450 observations), additional behavioural variants are represented within QT Clusters A, C, D, E, F, G, H, L, and M. 

Lateral Movement activities occur across multiple QT clusters, including QT Cluster A and QT Cluster J. Data Exfiltration is comparatively sparse and is represented primarily within QT Cluster J. Importantly, QT Cluster J contains both Lateral Movement and Data Exfiltration flows, indicating that the clustering process identified behavioural similarities between these activities. Consequently, although Data Exfiltration is not directly represented in QT Cluster A, it is not behaviourally isolated from the activities contained within the reference cluster. 

\subsubsection{Best Baseline Cluster Selection} 

To establish a representative baseline behavioural cluster, a Greedy Stage-Coverage Selection Rule (GSCSR) is adopted. Under this rule, QT clusters are ranked according to the number of distinct attack stages they represent. The cluster providing the highest attack-stage coverage is selected as the reference cluster. Once selected, all attack stages represented within that cluster are marked as covered. Subsequent QT clusters are then examined iteratively. For each cluster, instances belonging to attack stages that have already been covered are excluded, while instances associated with previously uncovered attack stages are retained. This process avoids redundant representation of already-covered attack behaviours.

As results, clusters \textbf{A} and \textbf{J} were selected for baseline construction. QT Cluster \textbf{A} contains the largest concentration of malicious flows and provides coverage of three attack stages, namely Reconnaissance, Foothold Establishment, and Lateral Movement. Accordingly, these stages were designated as covered. QT Cluster \textbf{J} contains instances of both Lateral Movement and Data Exfiltration. Because Lateral Movement is already represented in QT Cluster \textbf{A}, the corresponding instances in QT Cluster \textbf{J} were excluded. Only the Data Exfiltration instances were retained, as they represent a previously uncovered attack stage. Consequently, the baseline comprises QT Cluster \textbf{A} together with the retained Data Exfiltration instances from QT Cluster \textbf{J}, thereby achieving coverage of all attack stages while avoiding redundant representation of previously covered behaviours.

\subsection{Training and Evaluation}
\label{sec:evaluation}
\begin{figure*}
    \centering
    \includegraphics[width=1\linewidth]{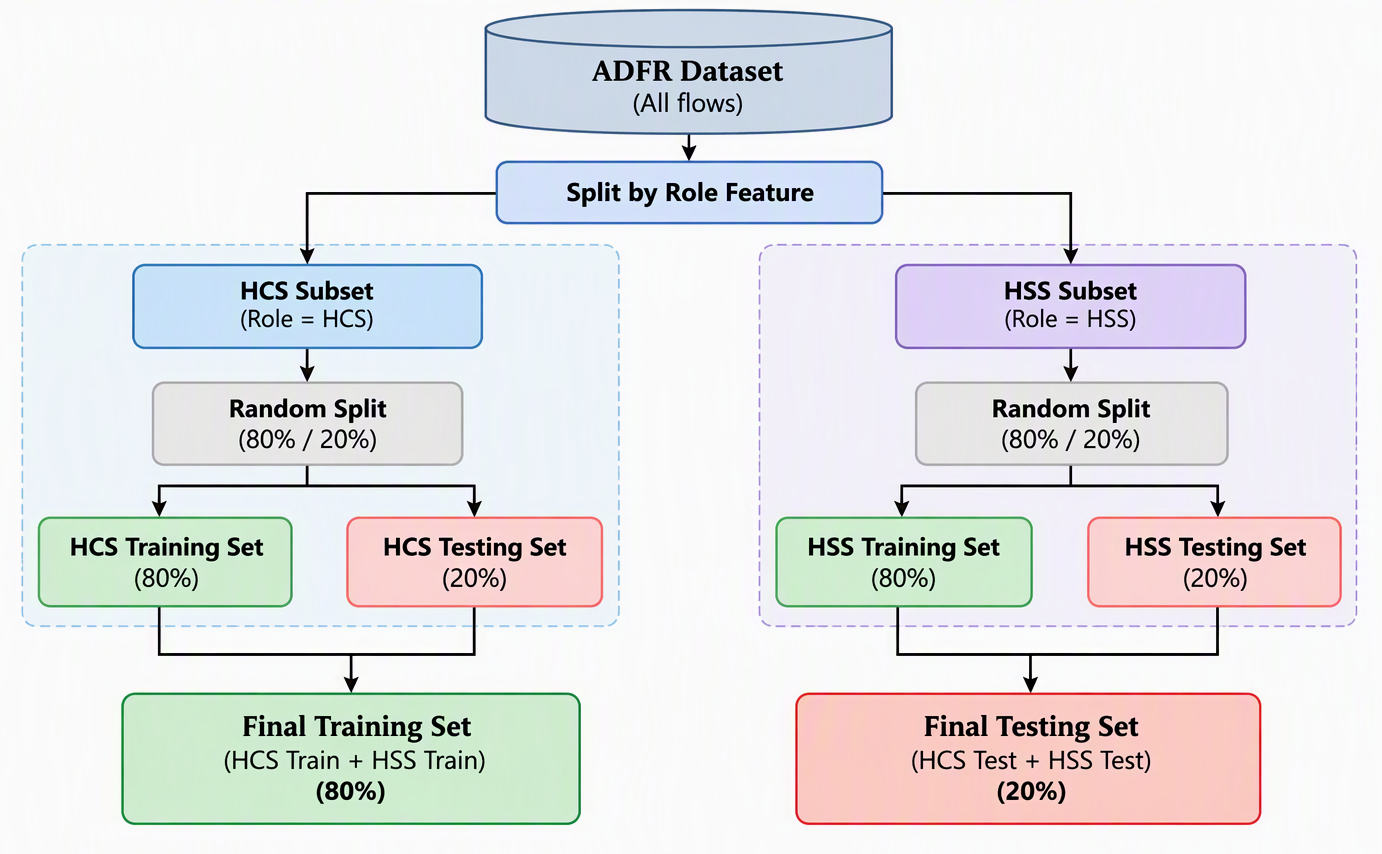}
    \caption{Role-stratified Training and Testing Partition Process}
    \label{fig:partitioning}
\end{figure*}

Having merged the samples from Domains A and J, the next step is to divide the resulting dataset into training and testing sets. Rather than applying a direct random split to the entire dataset, a role-stratified partitioning strategy is employed, as illustrated in Fig. \ref{fig:partitioning}. First, the ADFR dataset is partitioned into HCS and HSS subsets according to the Role feature. Each subset is then independently divided into training (80\%) and testing (20\%) partitions using random sampling. The resulting HCS and HSS training partitions are merged to form the final training set, while the corresponding testing partitions are combined to create the final testing set. This approach preserves the distribution of both roles across the training and testing datasets, thereby reducing potential bias caused by role imbalance and ensuring a more representative evaluation.

We trained four representative one-class anomaly detection models: One-Class Support Vector Machine (OCSVM), Isolation Forest (IF), Local Outlier Factor (LOF) and stackable autoencoder (SAE). Once trained, the models were saved for subsequent cross-environment evaluation. No additional training or fine-tuning was performed during this stage. Instead, the pre-trained models were directly evaluated on external datasets, enabling an unbiased assessment of their robustness and generalisation capabilities across different environments.

To benchmark our model against existing approaches, we consider the following
evaluation metrics rather than overall accuracy, as they provide a more
informative assessment of semi-supervised detection performance:
\begin{equation}
Accuracy =
\frac{TP + TN}
{TP + TN + FP + FN}
\end{equation}

\begin{equation}
Precision =
\frac{TP}
{TP + FP}
\end{equation}

\begin{equation}
Recall/TPR =
\frac{TP}
{TP + FN}
\end{equation}

\begin{equation}
FPR =
\frac{FP}
{FP + TN}
\end{equation}

\begin{equation}
F1 =
2 \times
\frac{Precision \times Recall}
{Precision + Recall}
\end{equation}

\begin{itemize}
\item \textbf{Precision:} \textit{When the model predicts an instance as malicious, how often is it actually malicious?}

\item \textbf{Recall:} \textit{How effectively does the model detect actual malicious instances, minimising false negatives?}

\item \textbf{FPR:} \textit{How often does the model incorrectly classify benign instances as malicious, resulting in false alarms?}

\item \textbf{F1-score:} \textit{How effectively does the model balance precision and recall when detecting malicious instances?}

\end{itemize}

As presented in Table ~\ref{tab:models_performance}, among the four currently evaluated classifiers, iSAE is clearly the strongest. It has the highest F1 and precision while producing zero false positives. OCSVM has slightly higher recall, but at a substantially higher FPR. Next, we evaluate the iSAE saved model on different datasets for cross-environment assurance. As presented in Table~\ref{tab:results}, iSAE improves performance when transferred to different unseen environments. For instance, we can notice an improvement of up to 6.45\% in precision and 0.0971 in FPR. The recall remains the same in CTU and CICIDS environments because they use the same malicious samples from the DAPT 2020 dataset. This cross-environment can be generalized using macro-average, so we get 99.96\% precision, 93.89\% recall, 96.83\% F1-score, and 0.0007 FPR, demonstrating robust and consistent performance with a very low false-positive rate across different environments. 
\begin{table}[htbp]
\centering
\caption{ADFR-Based Models Performance on DAPT 2020 UNSEEN}
\label{tab:cluster0_performance}
\begin{tabular}{lcccc}
\hline
\textbf{Model} & \textbf{Precision} & \textbf{Recall} & \textbf{F1} & \textbf{FPR} \\
\hline
iSAE      & 0.9355 & 0.9389 & 0.9372 & 0.0971 \\
LOF              & 0.9355 & 0.8637 & 0.8982 & 0.0893 \\
Isolation Forest & 0.8777 & 0.8764 & 0.8770 & 0.1830 \\
OCSVM            & 0.9156 & 0.9456 & 0.9304 & 0.1306 \\
\hline
\end{tabular}
\end{table}

\begin{table}[htbp]
\centering
\caption{ADFR-Based Models Performance on UNSEEN CROSS-ENVIRONMENT CICIDS2017}
\label{tab:models_performance}
\begin{tabular}{lcccc}
\hline
\textbf{Model} & \textbf{Precision} & \textbf{Recall} & \textbf{F1} & \textbf{FPR} \\
\hline
iSAE       & 1.0000 & 0.9389 & 0.9685 & 0.0000 \\
LOF               & 0.9740 & 0.8637 & 0.9155 & 0.0037 \\
Isolation Forest  & 0.7708 & 0.8764 & 0.8202 & 0.0412 \\
OCSVM             & 0.6509 & 0.9456 & 0.7711 & 0.0802 \\
\hline
\end{tabular}
\end{table}

\begin{table}[htbp]
\centering
\caption{ADFR-Based Models Performance UNSEEN CROSS-ENVIRONMENT-CTU }
\label{tab:cluster0_performance}
\begin{tabular}{lcccc}
\hline
\textbf{Model} & \textbf{Precision} & \textbf{Recall} & \textbf{F1} & \textbf{FPR} \\
\hline
iSAE      & 0.9992 & 0.9389 & 0.9681 & 0.0014 \\
LOF              & 0.9957 & 0.8637 & 0.9250 & 0.0072 \\
Isolation Forest & 0.9983 & 0.8764 & 0.9334 & 0.0029 \\
OCSVM            & 0.9747 & 0.9456 & 0.9599 & 0.0472 \\
\hline
\end{tabular}
\end{table}

\begin{table*}[htbp]
\centering
\caption{Best Models }
\label{tab:results}
\resizebox{\textwidth}{!}{%
\begin{tabular}{l|p{3.0cm}|c|c|c|c}
\hline
\textbf{Configuration} &
\textbf{\makecell{Model}} &
\textbf{Precision} &
\textbf{Recall} &
\textbf{F1-Score} &
\textbf{FPR} \\
\hline

Same Environment -Unseen
& CICFlowmeter - LOF
& 96.08\%
& 33.40\%
& 49.57\%
& 0.465 \\
\hline

Same Environment - Unseen
& ADFR -iSAE
& 93.55\%
& 94.89\%
& 93.72\%
& 0.0971 \\
\hline

Cross-Environment - CTU
& ADFR -iSAE
& 99.92\%
& 93.89\%
& 96.81\%
& 0.0014 \\
\hline

Cross-Environment - CICIDS2017
& ADFR -iSAE
& 100.00\%
& 93.89\%
& 96.85\%
& 0.0000 \\
\hline

\textbf{Cross-Environment - Macro-Average}
& \textbf{ADFR -iSAE}
& \textbf{99.96\%}
& \textbf{93.89\%}
& \textbf{96.83\%}
& \textbf{0.0007} \\
\hline

\end{tabular}%
}
\end{table*}

\begin{table*}[htbp]
\centering
\caption{Results Comparison with related Studies on APT detection.}
\label{tab:results_comparison}
\resizebox{\textwidth}{!}{%
\begin{tabular}{l|p{3.0cm}|c|c|c|c|p{6.0cm}}
\hline
\textbf{Study} &
\textbf{\makecell{Main Detection\\Technique}} &
\textbf{Precision} &
\textbf{Recall} &
\textbf{F1-Score} &
\textbf{FPR} &
\textbf{Major Observation} \\
\hline

Genetic Programming-GPC~\cite{AlMamun2024APT} &
Machine Learning &
37.87\% &
98.22\% &
93.61\% &
0.0195 &
\makecell[l]{Statistical features dependent;\\
noisy samples} \\
\hline

FEGP-Based~\cite{AlMamun2024FEGP} &
Machine Learning &
-- &
-- &
\makecell{98.58\%\\99.97\%} &
\makecell{0.0036\\0} &
\makecell[l]{Does not preserve the distinction between\\
normal and malicious traffic labels.\\
Instead, it represents a one-versus-rest\\
discrimination for each APT stage.\\
High class imbalance.\\
Statistical features dependent.} \\
\hline

Multi-Stage Autoencoder~\cite{Neuschmied2022APT} &
Deep Learning &
\makecell{90.80\%\\49.00\%} &
\makecell{91.90\%\\41.90\%} &
\makecell{91.30\%\\45.20\%} &
\makecell{0.1335\\0.1087} &
\makecell[l]{Statistical-dependent features and\\
noisy samples (DAPT2020)} \\
\hline

E-GAT-LSTM~\cite{Liao2024MultiStep} &
Deep Learning &
\makecell{89.66\%\\89.27\%} &
\makecell{98.20\%\\99.23\%} &
\makecell{93.74\%\\81.12\%} &
-- &
\makecell[l]{Statistical features dependent.\\
Connection-identity features dependent.\\
Noisy samples (DAPT2020)} \\
\hline

GNN-Transformer~\cite{Xie2026HybridGNNTransformer} &
Deep Learning &
-- &
-- &
-- &
-- &
\makecell[l]{Repeated features (original) and\\
the same features in a different-\\
format (grayscale).\\
Statistical features dependent.\\
99.24\% accuracy.} \\
\hline

{$\triangle$Traffic2Chain}~\cite{Xie2025Traffic2Chain}
 &
Rule-Based &
\makecell{97.01\%\\88.89\%\\99.99\%} &
\makecell{99.75\%\\88.89\%\\91.32\%} &
\makecell{98.36\%\\88.89\%\\95.46\%} &
\makecell{0.0025\\0.0065\\0.0005} &
The results are for classification of alerts detected by predefined rules \\
\hline

XGBoost~\cite{Maindargi} &
Machine Learning &
-- &
-- &
91.36\% &
0.021 &
\makecell[l]{Statistical features dependent.\\
Cross-environment not evaluated.\\
Cross-domain robustness not evaluated.} \\
\hline

\makecell[l]{\textbf{ADFR-iSAE [This Study]}}&
\textbf{Deep Learning} &
\makecell{\textbf{99.96\%}} &
\makecell{\textbf{93.89\%}}&
\makecell{\textbf{96.83\%}} &
\makecell{\textbf{0.0007}} &
\makecell[l]{}\\
\hline
\end{tabular}
}
\end{table*}
\subsection{CICFlowmeter Vs. ADFR}
\begin{figure*}
    \centering
    \includegraphics[width=1\linewidth]{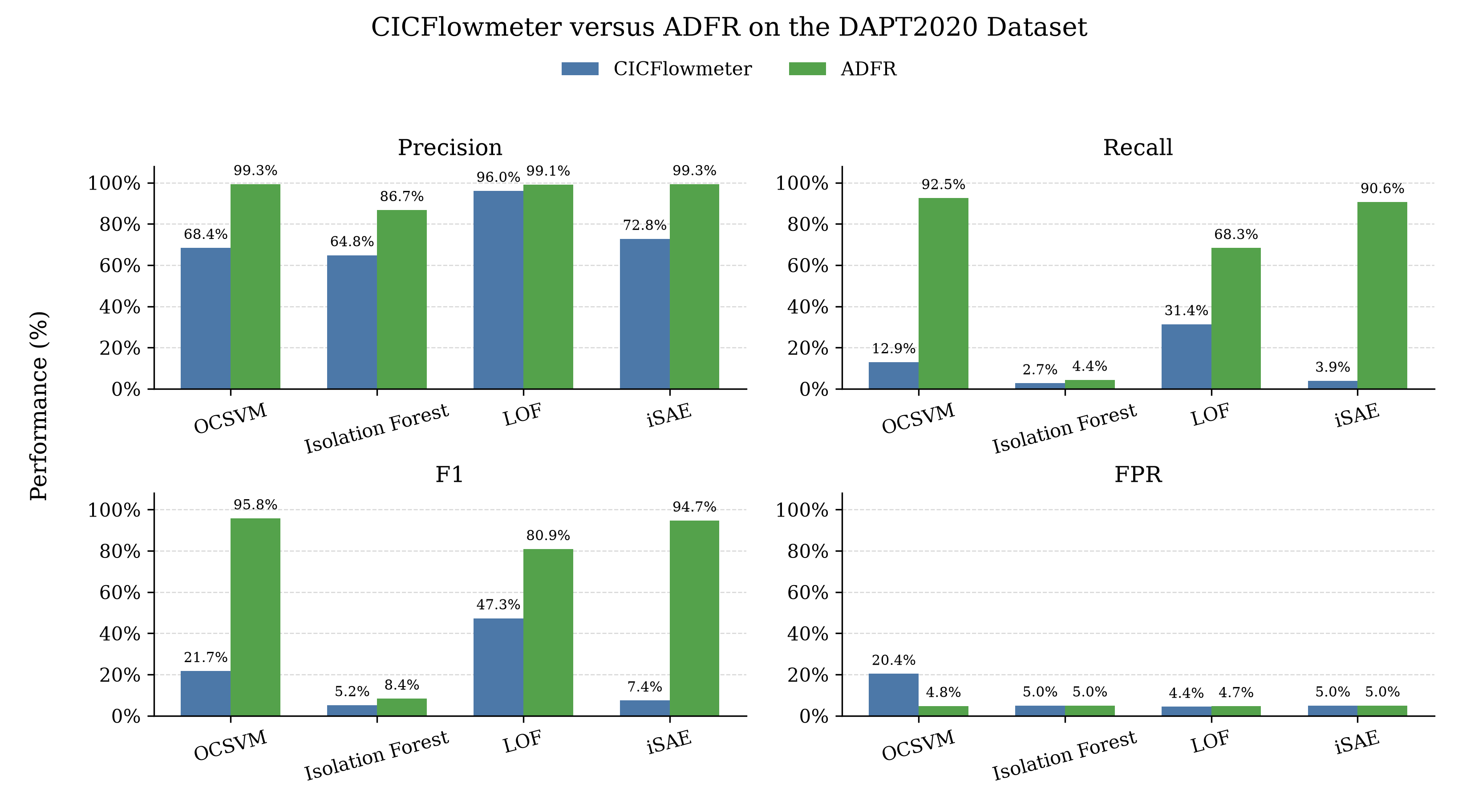}
    \caption{CICFlowmeter and ADFR Comparison}
    \label{fig:cicvsadfr}
\end{figure*}
Since our approach relies on the Adaptive Flow Reconstruction (ADFR) technique rather than the traditional CICFlowMeter-based flow reconstruction, it is important to evaluate the performance of both approaches. For CICFlowMeter-based models, we used the original processed DAPT 2020 dataset generated using the CICFlowMeter methodology. As the dataset contains duplicate benign samples across multiple daily files, all benign records were removed from the day-specific files and replaced with the benign traffic samples from the Monday capture only. The resulting dataset was then merged into a single CICFlowMeter-based dataset. For the ADFR-based models, we used the ADFR dataset derived from the same DAPT 2020 environment, as described previously. We divided the CICFlowMeter dataset into 80\% for training and 20\% for random testing (the role-stratified technique is not supported). To prevent the models from learning environment-specific communication patterns, connection identity features, including source IP address, source port, destination IP address, destination port, and connection identifier, were excluded from the training process. For ADFR-dataset, we used the same sampling process as in proposed method~\ref{fig:partitioning}. 

The results of this experiment are presented in Fig. \ref{fig:cicvsadfr}. A substantial performance gap can be observed between the two flow reconstruction approaches. Across all evaluation metrics, ADFR-based models consistently outperform their CICFlowMeter-based counterparts. Among the CICFlowMeter models, LOF achieved the best overall performance. However, it failed to detect more than 50\% of malicious activities, resulting in an F1-score of only 49.57\%. This comparative experiment did not consider cross-environment evaluation.

When compared with the ADFR-based results, these findings clearly demonstrate the effectiveness of ADFR as an alternative to the traditional CICFlowMeter flow reconstruction approach. The superior performance achieved by all ADFR-based models indicates that accurate flow direction reconstruction plays a critical role in improving intrusion detection performance.

Compared with previous related works evaluated, this framework achieves a high performance balance across all evaluation metrics while maintaining cross-environment performance and using behaviour-only features for robustness, generalisation and cross-environment fit. Although Traffic2Chain~\cite{Xie2025Traffic2Chain} reports strong detection performance, the results are not directly comparable to our model, as the main detection relies on predefined rules, while the subsequent learning components operate on already generated alerts.

\section{Conclusion  \& Future Work}
In this work, we proposed a new framework for detecting Advanced Persistent Threat (APT) intrusion activities based on novel adaptive flow reconstruction techniques (ADFR) and an Inverse Stacked Autoencoder (iSAE)  machine learning model that that generalize features and  maintain performance across different environments. It is a malicious-pattern-trained model to be deployed in a normal work environment. The performance shows that the model works without causing significant false alarm rates while detecting most attacks. This assumes that the malicious samples used for training cover most attack behaviours. However, the study on the quality of malicious samples is outside this study and is encouraged for future work.  In addition, we extended the DAPT2020 dataset with new attack domain profiles to support further research.

\bibliographystyle{elsarticle-num}
\bibliography{library}
\end{document}